\documentclass[sigconf]{acmart}

\usepackage{multirow}
\usepackage{enumitem}

\AtBeginDocument{%
  }

\setcopyright{acmlicensed}
\copyrightyear{2027}
\acmYear{2027}
\acmDOI{XXXXXXX.XXXXXXX}
\acmConference[HRI '27]{ACM/IEEE International Conference on Human-Robot Interaction}{March 8–12, 2027
}{Santa Clara, CA, USA}

\usepackage{tabularx}
\usepackage{graphicx}
\usepackage{float}                 %
\usepackage{xr}                    %
\begin{document}

\title{Can Human-Human and Human-Robot Conversation Share a Brain Encoding Model?}

\author{Ricardo Santana}
\authornote{Both authors contributed equally to this research.}
\affiliation{%
  \institution{KTH Royal Institute of Technology}
  \city{Stockholm}
  \country{Sweden}}
\email{crsa@kth.se}

\author{Ekaterina Torubarova}
\authornotemark[1]
\affiliation{%
  \institution{KTH Royal Institute of Technology}
  \city{Stockholm}
  \country{Sweden}}
\email{ekator@kth.se}

\author{Julia Uddén}
\affiliation{%
  \institution{Stockholm University}
  \city{Stockholm}
  \country{Sweden}}
\email{julia.udden@psychology.su.se}

\author{Andre Pereira}
\affiliation{%
  \institution{KTH Royal Institute of Technology}
  \city{Stockholm}
  \country{Sweden}}
\email{atap@kth.se}

\renewcommand{\shortauthors}{Santana et al.}

\begin{abstract}
Human–robot interaction research relies largely on subjective and behavioral measures, which capture cognitive state coarsely and intermittently. 
Predictive neuroscience offers a complementary perspective through brain encoding models that predict continuous patterns of neural activity from ongoing multimodal interaction. 
We adapt a TRIBE-based multimodal whole-brain encoding model to HRI and evaluate it across two conversational fMRI datasets comprising 70 participants. 
Both use the Furhat robot platform but differ substantially in interaction design: one uses pre-scripted utterances, synthetic speech, and minimal robot movement, while the other uses virtual-reality teleoperation with natural speech and spontaneous facial and head movement. 
We test whether encoding models transfer between human–human (HH) and human–robot (HR) conversation, which multimodal input differences are associated with transfer, and how well models generalize across corpora. 
Transfer is asymmetric in the corpus with larger HH--HR differences in its multimodal dynamics: HH-trained models transfer to HR better than the reverse. 
No significant transfer cost is observed in the corpus with smaller HH--HR differences. 
Partner video differs most between HH and HR input dynamics and shows the strongest participant-level association with transfer cost, though this association is correlational and does not survive correction across input channels.
In the brain, the HH--HR condition difference is focal and predominantly visual, whereas applying a robot-trained model to human conversation reduces prediction across all cortical networks.
Across datasets, a corpus mismatch costs more than a partner mismatch, while joint training does not reduce prediction accuracy.
Together, these findings suggest that transfer between HH and HR conversation may depend on the multimodal dynamics and broader context of the interaction, rather than on partner category alone.
\end{abstract}



\maketitle

\section{Introduction}
\label{sec:introduction}
Human--robot interaction (HRI) research traditionally relies on behavioral or subjective self-reported measures \cite{bethel2010review}, which provide limited access to how users’ affective and cognitive states evolve continuously during interaction. 
While the field increasingly looks toward employing physiological or neural data for objective insights into how users perceive robots \cite{wykowska2016embodied,henschel2020social,de2024focus,pereira2025capturing}, in practice these methods are frequently constrained to rigid, event-based paradigms that fail to capture the dynamic flow of natural interaction.
This limitation echoes a broader shift in neuroscience toward naturalistic paradigms that study brain function beyond tightly controlled stimuli \cite{schilbach2013toward,matusz2019we}. 
However, in HRI, these physiological approaches have been used primarily for \textit{descriptive} or exploratory analyses. 
In contrast, recent work suggests a shift toward \textit{predictive} neuroscience \cite{naselaris2011encoding,yarkoni2017choosing}, which is particularly relevant for real-world HRI.
State-of-the-art brain encoding models have demonstrated promising results in predicting brain activity in response to dynamic multimodal stimuli, initially in passive perception \cite{d2026tribe}, and recently transferred to active conversational settings, as we show in our previous work \cite{santana2027}. Here, we apply such a model to HRI via transfer learning, systematically evaluating it on two distinct brain imaging datasets, which are, to our knowledge, the only ones that combine brain data with multimodal recordings (video, audio, text) from both human--human (HH) and human--robot (HR) conversations \cite{torubarova2025neuroengage, rauchbauer2020multimodal}. They share the same robotic platform (Furhat \cite{al2012furhat}), but differ in interface and interaction scenario. 

Our aim is twofold. First, from an HRI perspective, understanding the neural processes engaged during HRI and the contribution of different input modalities to brain prediction can directly inform future interface design. 
Second, from a computational neuroscience perspective, we aim to build a richer and more robust model of the brain in interaction. We address three research questions, each with a corresponding hypothesis:

\vspace{0.3em}
\noindent\textbf{\textit{RQ1:}} Do brain encoding models transfer between HH and HR conversation, and is this transfer symmetric?

\begin{itemize}[leftmargin=1.6em, topsep=0.05em, itemsep=0pt, parsep=0pt, partopsep=0pt]
    \item \textbf{\textit{H1:}} Transfer is asymmetric, with a smaller loss from HH to HR than the reverse, i.e.\ HH is the more informative training set.
\end{itemize}

\noindent\textbf{\textit{RQ2:}} Which input modalities account for transfer differences between HH and HR, and where are they expressed in the brain?

\begin{itemize}[leftmargin=1.6em, topsep=0.05em, itemsep=0pt, parsep=0pt, partopsep=0pt]
    \item \textbf{\textit{H2:}} Stronger transfer differences will occur for modalities that differ between HH and HR, particularly the partner's voice and video, and will be reflected in corresponding sensory networks.
\end{itemize}

\noindent\textbf{\textit{RQ3:}} How well do encoding models generalize across corpora, and does training jointly on both corpora improve generalization?

\begin{itemize}[leftmargin=1.6em, topsep=0.05em, itemsep=0pt, parsep=0pt, partopsep=0pt]
    \item \textbf{\textit{H3:}} Cross-corpus generalization is worse than within-corpus generalization, and this cost exceeds the cost of a within-corpus partner mismatch. Joint training does not reduce accuracy.
\end{itemize}
\section{Related Work}
\subsection{Neuroscience of HRI}
Neural measures in HRI primarily rely on electroencephalography (EEG), functional near-infrared spectroscopy (fNIRS), and functional magnetic resonance imaging (fMRI) \cite{henschel2020social}. 
Wearable methods such as EEG and fNIRS offer high temporal resolution (ms-scale) and the possibility of face-to-face embodied interaction, but suffer from low spatial resolution (particularly in low-channel wearable configurations) and artifacts caused by motion in naturalistic interaction. 
Importantly, these surface-based methods are also blind to deeper cortical structures, such as the medial prefrontal and posterior cingulate cortices, which play a key role in communicative processing, important for HRI. 

fMRI, on the other hand, allows mm-scale spatial resolution, but has slow temporal resolution (due to the blood-oxygen-level-dependent (BOLD) signal, which forms the basis of the fMRI response, peaking around 5--6\,s post-stimulus). 
Higher-order processes involved in social cognition, however, generally unfold over longer timescales of minutes rather than milliseconds. 
High spatial resolution allows us to further map the signal to the brain's anatomical structures and interactions between them that form large-scale brain networks \cite{yeo2011organization}. Activity in different networks can then allow us, to a certain extent, to break down the multidimensional nature of HRI into functional components, e.g.\ listening, planning, and mentalizing. 
It is important to note, however, that the fMRI hardware does not allow true face-to-face interaction and limits it to on-screen interaction, which is a crucial limitation for strictly embodied HRI applications. 

EEG in HRI is often used for real-time affective state recognition, e.g., emotional state \cite{esfahani2011using,toichoa2021emotion,staffa2023eeg,d20243d,mai2024wearable}, engagement \cite{alimardani2021assessment,pang2026multimodal}, or trust \cite{shayesteh2022workers,campagna2023trust, xu2024trust}. 
Another avenue is motor cooperation \cite{lana2015detection,memar2018eeg, cooper2020eeg,buerkle2021eeg} and operating control via brain-robot interfaces \cite{zhang2025mind}. While focused on real-time state prediction, the primary application of the neural signal in these studies is to provide robots with an additional modality for facilitating real-time interaction. 

In contrast, the focus of the majority of fMRI HRI studies has been foundational rather than applied: investigating the neural correlates of social cognition to understand how artificial agents \textit{per se} are processed and represented in the brain. 
Typically, these studies use block designs and derive group-average statistical contrasts between conditions. 
Various social concepts have been investigated by comparing HRI to human--human interaction (HHI). For instance, studies on empathy show that shared affective networks (e.g., anterior insula and midcingulate cortex) are recruited in both HHI and HRI \cite{rosenthal2014investigations,cross2019neurocognitive,wu2024we}. The ventromedial prefrontal cortex (vmPFC) tracks subjective likability of artificial agents as a nonlinear function of humanlikeness, linked to the Uncanny Valley effect \cite{rosenthal2019neural}, while Default Mode Network (DMN) regions %
are modulated by perceived intentionality \cite{krach2008can,hegel2008theory,chaminade2012fmri,ozdem2017believing}. 
Findings in action observation show that the motor system can resonate with robotic actions \cite{gazzola2007anthropomorphic,miura2010effect}, but mismatches in artificial kinematics elicit prediction errors in the parietal cortex \cite{saygin2012thing}. 
More recently, conversational studies have shown the involvement of the DMN as well as core language regions in HRI \cite{rauchbauer2019brain,spatola2022precuneus,hogenhuis2022domain,torubarova2023investigating,torubarova2025neuroengage}. 

\subsection{Brain Encoding Models}
Models ranging from linear regressions relying on hand-crafted features to deep supervised networks and, ultimately, self-supervised transformers have been effectively used to predict brain responses across various perceptual modalities. These include visual processing of images \cite{kay2008identifying,yamins2014performance,gucclu2015deep,eickenberg2017seeing} and video \cite{nishimoto2011reconstructing,wen2018neural,sartzetaki2025one,gifford2023algonauts}; auditory processing of speech \cite{santoro2014encoding,kell2018task,giordano2023intermediate,millet2022toward,vaidya2022self}; and linguistic processing \cite{mitchell2008predicting,wehbe2014simultaneously,huth2016natural,jain2018incorporating,toneva2019interpreting,schrimpf2021neural,goldstein2022shared, caucheteux2022brains}. 
Across all modalities, the architectural shift from shallow, hand-tuned linear models to deep, self-supervised models improved both predictive accuracy and hierarchical alignment between model layers and cortical regions.

Until recently, however, these encoding models were strictly unimodal, while a model suitable for naturalistic HRI must integrate parallel data channels. 
Recently, a series of models was developed to predict brain responses from trimodal movie stimuli encompassing video, audio, and lexical context \cite{schad2025vibe,villanueva2025predicting,eren2025multimodal,d2025tribe,gokce2026mirage}. 
Many of these architectures derive from the Algonauts 2025 challenge \cite{gifford2024algonauts}, notably the winning model TRIBE \cite{d2025tribe}, which was subsequently expanded into TRIBE v2 \cite{d2026foundation}, a foundation model leveraging over 1,000 hours of data from more than 700 participants. 

Crucially, a major limitation of these foundational encoding models is their reliance on exclusively passive perceptual data. In HRI, a user does not merely perceive input but actively engages with a robot, ultimately influencing its responses and behavior, which an ecologically valid encoding model must account for. 
To date, the only multimodal whole-brain encoding model of live interaction is that of \citet{santana2027}, which adapts pretrained TRIBE v2 to HH conversations.
Building upon this, we propose the first adaptation of this interactive architecture to HR conversations.
\section{Method}
\subsection{Data}
To our knowledge, the two datasets used in this study are the only multimodal conversational datasets that include both HH and HR fMRI data together with two-speaker audio, confederate video, and text (Table \ref{tab:datasets}): \citet{rauchbauer2020multimodal} (hereafter Rauchbauer) and \citet{torubarova2025neuroengage} (NeuroEngage).
In each dataset, the participant in the fMRI scanner was connected to a confederate (a human or a robot) in another room via bidirectional audio and unidirectional video (from confederate to participant) link.
The robot condition in each dataset used Furhat \cite{al2012furhat}, a humanoid robotic head with a back-projected face mask, capable of head movements, facial expressions, and lip sync. The robot was operated via two different Wizard-of-Oz (WoZ) methods described below. 
Both datasets were designed to study social cognition during conversation, but differ in how the robot condition was implemented. A key design goal of NeuroEngage was to minimize behavioral differences between HH and HR through a high-fidelity WoZ interface, better reflecting the capabilities of current and future conversational robots.

\begin{table}[t]
\caption{Comparison of the datasets used in the current study.}
\centering
\small
\begin{tabularx}{\columnwidth}{@{}lXX@{}}
\toprule
\textbf{Attribute} & \textbf{Rauchbauer} \cite{rauchbauer2020multimodal} & \textbf{NeuroEngage} \cite{torubarova2025neuroengage} \\ \midrule
Robot     & Furhat (customized face)                          & Furhat (customized face)                             \\
WoZ method         & Tablet UI                      & VR telepresence                     \\
Conversation Task & Goal-based & Free on topic \\
Robot's content      & 30 pre-written utterances              & Unconstrained                          \\
Voice              & Built-in TTS                     & Natural human                                  \\
Design  & Within-subject & Between-subject \\
Participants & 25                                & 26 HH, 19 HR          \\
Conversations    & 297 HH + 295 HR (1-min)                      & 78 HH + 56 HR (10-min)                         \\
Total data         & 592 min                                           & 1,340 min                                            \\ \bottomrule
\end{tabularx}
\label{tab:datasets}
\end{table}

\subsubsection{Rauchbauer Dataset}
Participants alternated between a human (two experimenters, gender-matched to the participant) and a robot (with a gender-matched voice and face mask and accessories to resemble the experimenters) partner in one session, in French, each conversation opening with an advertisement image the pair had to interpret jointly. The robot was driven from a tablet offering 30 pre-written utterances (image-specific statements and generic feedback) delivered by a built-in Text-to-Speech (TTS) engine.

\subsubsection{NeuroEngage Dataset}
Each participant met only one partner, in Swedish, freely discussing ethical dilemmas (e.g.\ ``Should we have robot judges in the future?'') as they would with a friend. 
Here, 26 HH and 19 HR participants were analyzed after excluding participants with missing modality data (see Table \ref{tab:datasets}).
A single female experimenter played the human confederate and operated the robot through a custom virtual reality telepresence interface \cite{torubarova2026users}: a Meta Quest Pro with eye and face tracking drove the robot's facial expressions, gaze, head and lip movements in real time, and she spoke in both conditions, keeping her natural voice, turn-taking and spontaneous content.

\subsection{Setup}
\label{sec:setup}

\begin{figure}
    \centering
    \includegraphics[width=\linewidth]{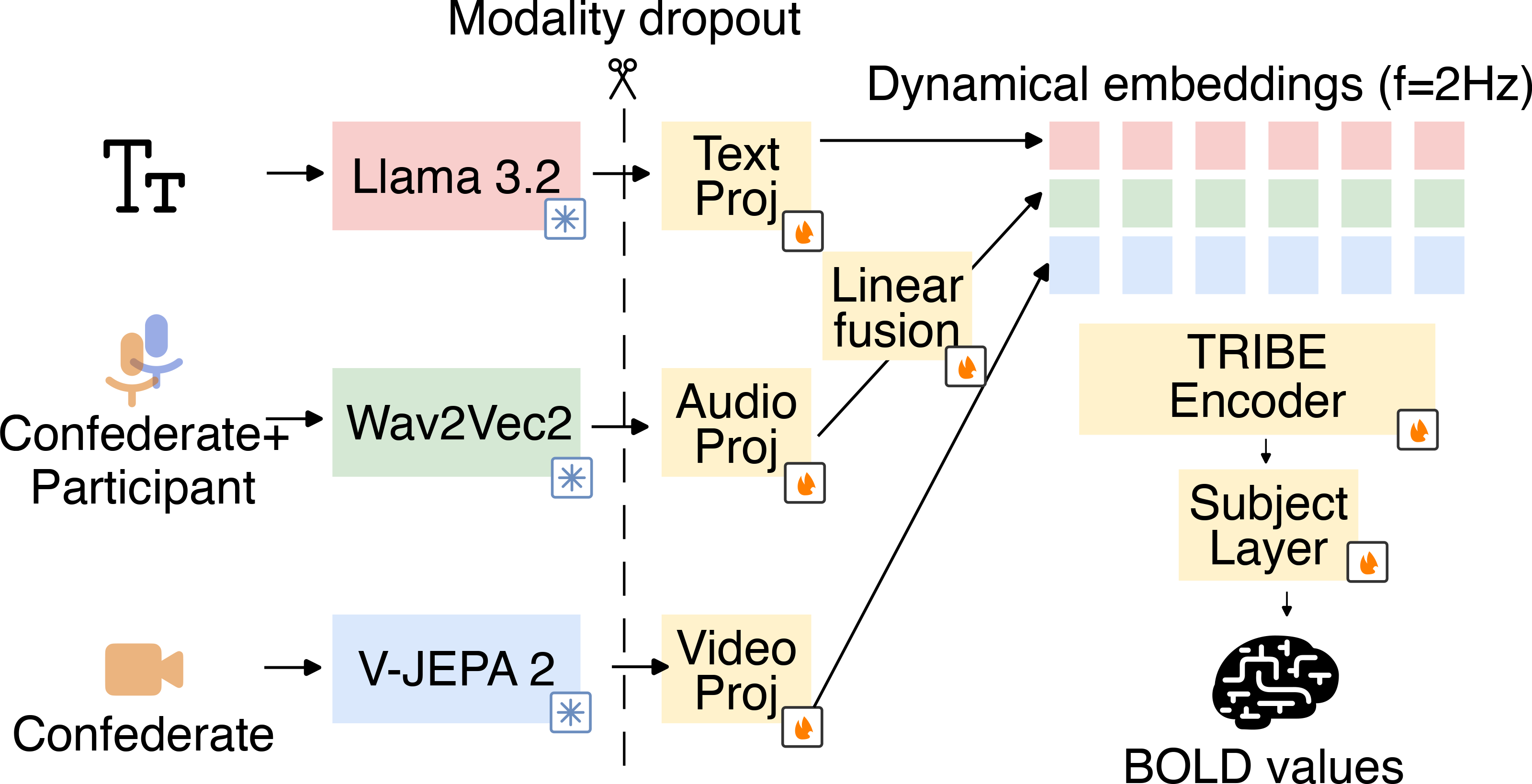}
    \caption{Overview of the adapted TRIBE v2 architecture. Frozen text, dual-speaker audio, and video embeddings are projected and combined before the temporal encoder and participant-conditional readout for BOLD prediction.}
    \label{fig:tribe}
\end{figure}

Our architecture, shown in Figure~\ref{fig:tribe}, follows \citet{santana2027}, who adapt the passive-perception TRIBE model \cite{d2026tribe} for live conversation.
We frame conversational brain encoding as a sequence regression task within a whole-brain surface space, mapping a temporal window of multimodal stimulus features (text, audio, video) to the vertexwise BOLD signal. 
To achieve this, representations are extracted across three modalities using frozen, pretrained models that are all aligned to a shared 2\,Hz grid.  
\textbf{Text} features come from transcriptions of each speaker via Llama-3.2-3B \cite{grattafiori2024llama}, processing consecutive words within a shifting 1024-token span. \textbf{Audio} features come from Wav2Vec-BERT 2.0 \cite{chung2021w2v}. The participant's stream is first denoised with Adobe Enhance Speech\footnote{\url{https://podcast.adobe.com/en/enhance}}; then each speaker's stream is processed independently in 60-s blocks and routed through separate audio projectors before a newly initialized combined linear layer. \textbf{Video} features come from V-JEPA 2 \cite{assran2025v}, fed the 4\,s of the confederate's video immediately preceding each sampling point.

fMRI volumes are preprocessed with fMRIPrep v21.0.1 \cite{esteban2019fmriprep} and projected to fsaverage5 using Neuralset \cite{king2026neuralset}. Each run is then de-trended, z-scored, and resampled from its original repetition time (1.205\,s for Rauchbauer, 1.2\,s for NeuroEngage) to 1\,s. The per-timestep embeddings from all three modalities are mapped to a shared dimensionality and concatenated, and an 8-layer temporal transformer processes them in 100-TR blocks before a participant-conditional linear readout emits the response, so that one internal representation serves all participants. Individual differences are handled at three levels: each run is normalized, each participant has its own readout on top of the shared model, and a generic readout, trained by randomly dropping participant identity, is used for participants never seen in training. %
Targets are evaluated at 1-s intervals with a fixed 5-s offset which, together with the transformer's attention, accounts for the BOLD peak delay.

\subsection{Dataset-Specific Baseline Predictability}
\label{sec:floor}

Rauchbauer and NeuroEngage differ substantially in their temporal task structure.
Rauchbauer conversations follow the same one-minute fixed block sequence: image presentation, fixed stimuli and confederate order, participant initiates the dialogue \cite{rauchbauer2020multimodal}.
Thus, although the conversations themselves were natural, they had a similar temporal event structure across the dataset. This regularity matters for our encoding model. Each 60-s Rauchbauer conversation
is processed within a 100-timepoint window with a learned absolute positional embedding. Since conversations are aligned to the start of the window, the model can use position within the window to predict part of the brain signal, without using multimodal input. 
NeuroEngage does not have this fixed structure: its 10-min open-ended conversations are divided into windows whose positions are not tied
to a fixed sequence of task events. Consequently, absolute encoding accuracies should not be compared directly across the two datasets.

We quantify this schedule-driven baseline using four complementary controls that estimate how much brain activity can be predicted without matching conversational input: zeroing all input channels, pairing predictions with a mismatched segment, measuring response-to-response stereotypy, and fitting a clock-only model over position within the window. The zero-input model alone reaches 50--55\% of Rauchbauer's held-out-run accuracy and 59--66\% of its held-out-participant accuracy, and the four controls agree closely. Because this component could differ between HH- and HR-trained models, Section~\ref{sec:transfer} also tests transfer on the input-driven accuracy that remains once it is removed.
\section{Evaluation}
\label{sec:metrics}

\subsection{Prediction Accuracy}
\label{sec:metrics:accuracy}
We quantify prediction accuracy as the correlation between predicted and measured BOLD time courses. Let $r_{skv}$ denote the Pearson correlation between predicted and measured
response at vertex $v$ (considering $20{,}484$
vertices across both hemispheres) in run $k$ of participant $s$, computed across the
timepoints of that run. Correlations are computed separately within each run so that accuracy reflects how well the model tracks temporal variation within a conversation, rather than differences between runs. Accuracy is then aggregated in two
Fisher-averaged steps, first over vertices within a run and then over that
participant's held-out runs:
\begin{equation}
  \label{eq:accuracy}
  \hat z_{sk} \;=\; \frac{1}{V_{sk}}\sum_{v} \operatorname{artanh} r_{skv},
  \qquad
  \hat z_{s} \;=\; \frac{1}{K_{s}}\sum_{k=1}^{K_{s}} \hat z_{sk}.
\end{equation}
$V_{sk}$ counts the vertices with a finite correlation, excluding
the medial wall and any vertex with no variance in that run. %
$K_{s}$ counts participant $s$'s
held-out runs, collapsing folds (Section \ref{sec:regime}) and seeds. Every reported accuracy is the mean over participants of $\tanh \hat z_{s}$, given with the standard error of that mean (SEM). We report on the correlation scale because it is more interpretable and is used by prior work on these corpora \cite{santana2027}, while all inference is computed on the untransformed $\hat z_{s}$.

\subsection{Validation}
\label{sec:regime}

We evaluate out-of-sample generalization using five-fold cross-validation: the data are partitioned into five subsets of approximately equal size (folds), and a model is iteratively trained on four folds and tested on the remaining held-out fold, rotating so that every sample is predicted by a model that never saw it during training.
Two validation regimes are used. In \emph{held-out runs}, the folds partition the conversations of all participants, stratified by participant, so that every conversation is tested exactly once and every participant contributes training data to every fold. In Rauchbauer, each participant's roughly twelve one-minute conversations per condition are spread over all five folds, two or three per fold. In NeuroEngage, each participant's three 10-min conversations fall in three different folds, so each is predicted by a model trained on that participant's other two conversations and on all other participants. In both corpora the model has seen the participant, but never the conversation it predicts, and uses that participant's own readout. In \emph{held-out participants}, the participants themselves are split into five groups; the model trains on four and is tested on the fifth, rotating, so each participant is predicted by a model that never saw their data, through the generic readout. The first regime asks how well a model predicts new conversations of people it knows; the second how well it generalizes to new people. 

\subsection{Statistics}
\label{sec:metrics:stats}

All statistical inference treats the participant as the unit of replication and is computed on the Fisher-transformed accuracies $\hat z_{s}$. Whole-brain paired contrasts (comparing models on the same participants) use two-tailed paired $t$-tests on the per-participant difference in $\hat z_{s}$, reported with effect size $d_z$; unpaired contrasts between disjoint participant groups use two-tailed Welch’s $t$-tests.

To localize effects across the cortex, we aggregate vertex-wise predictions into 17 brain networks from the standard Yeo parcellation atlas \cite{yeo2011organization} that groups brain regions into large-scale functional systems. Network-level contrasts are evaluated using two-sided sign-flip permutation tests over participants.

To control for multiple comparisons, $p$-values are Holm-corrected within each stated family of tests (such as the four columns of a transfer grid, the four encoder channels, or the 17 functional networks); Holm-corrected permutation $p$-values across the 17 networks are denoted $q$. Confidence intervals (CI) are computed via percentile bootstrapping over participants, since standard errors across cross-validation folds that share the same participants understate uncertainty. Apparent nulls are evaluated with two one-sided equivalence tests (TOST; $\pm 0.02$ in Fisher-$z$): confirmed nulls are marked \textit{equivalence-established}, while remaining nulls are treated as power-limited.
\section{Experiments and Results}
\label{sec:results}

\subsection{HH--HR Transfer Is Asymmetric in Rauchbauer}
\label{sec:transfer}

\begin{figure*}[!t]
\centering
\includegraphics[width=\textwidth]{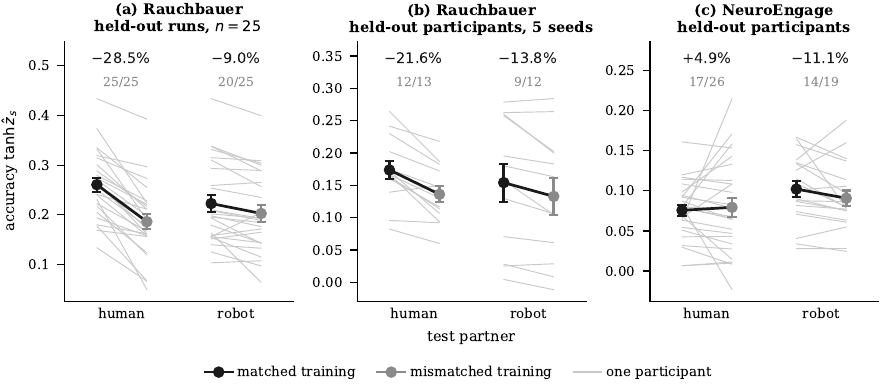}
\caption{Matched versus mismatched partner training. Black points show
prediction accuracy when the training and test partner match, and gray points
when they differ; thin lines connect the two scores for each participant.
Percentages show the relative change from matched to mismatched training, and
counts how many participants benefit from matched training. In (a), participants contribute to both test conditions; in (b, c),
the test conditions comprise disjoint participant groups. In (b), each participant's accuracy is averaged over five training seeds. Accuracy levels are
comparable only within each panel.}
\label{fig:twobytwo}
\end{figure*}

To address RQ1, we train encoders on HH and HR conversation and evaluate each on both partner conditions. Rauchbauer's within-subject design allows a held-out-runs analysis in which all 25 participants appear in both test conditions and are evaluated using their own learned readout (Figure~\ref{fig:twobytwo}a). For the held-out-participant analysis, the same 25 participants are split into disjoint HH-test ($n=13$) and HR-test ($n=12$) groups, so no participant appears in both test conditions (Figure~\ref{fig:twobytwo}b). NeuroEngage already consists of disjoint HH ($n=26$) and HR ($n=19$) cohorts, so transfer is evaluated only on unseen participants (Figure~\ref{fig:twobytwo}c).

\paragraph{Within participants.}
For Rauchbauer, training on the wrong partner costs $28.5\%$ when predicting HH conversation, with the matched model ahead for \emph{all} 25 participants ($\Delta z = -0.079$, $d_z = 1.78$), and $9.0\%$ when predicting HR conversation, with the matched model ahead for 20 of 25 ($\Delta z = -0.021$, $d_z = 0.71$, $p = .002$). The mismatch cost is therefore asymmetric: the HR-to-HH cost exceeds the HH-to-HR cost for 23 of 25 participants ($\Delta z = +0.057$, $d_z = 1.33$, $p < 10^{-6}$).
In a train $\times$ test design, this asymmetry is the main effect of the training condition: averaged across both test conditions, human-trained models outperform robot-trained models ($\Delta z = +0.029$, $d_z = 1.33$, $p < 10^{-6}$), while the test condition has no main effect ($\Delta z = +0.011$, $d_z = 0.23$, $p = .25$). In Rauchbauer, HH conversation is the better training set, while matching HR in size (Table~\ref{tab:datasets}). %

\paragraph{Task schedule.} %
To account for fixed time structure in Rauchbauer, we re-evaluated every model with all inputs removed, %
and recomputed transfer on the remaining input-driven accuracy (full minus zero-input). The stimulus-independent component shows no asymmetry ($\Delta z = -0.007$, $p = .32$). On input-driven accuracy the asymmetry remains ($\Delta z = +0.060$, $p < 10^{-5}$, 23 of 25), and the HR-to-HH cost persists ($\Delta z = +0.051$, $p < 10^{-6}$, 24 of 25) in all 17 networks ($q < .05$). %
The HH-to-HR cost disappears: on robot data, the HH-trained model scores slightly higher overall (n.s., $\Delta z = +0.009$, $p = .085$, 18 of 25) and significantly higher in Limbic A/B and Default B ($q \le .02$), showing the HR model’s raw advantage is stimulus-independent.

\paragraph{Between participants.} 
In Rauchbauer, averaging across five seeds to account for training variability, partner mismatch costs 21.6\% on HH ($\Delta z = -0.039$, $p = .0008$, 12 of 13) and 13.8\% on HR ($\Delta z = -0.022$, $p = .027$, 9 of 12, Holm-corrected); the asymmetry points in the same direction as within participants but is not significant ($p = .10$). In NeuroEngage, neither direction is significant (largest mismatch: 
$-11.1\%$ on HR, 14 of 19, $p = .10$ uncorrected, $.20$ corrected). Because these disjoint-group comparisons retain individual differences in the error term, they are less sensitive than the paired analysis.

\subsection{HH and HR Differ Most in Visual Dynamics}
\label{sec:inputs}

\begin{figure}[ht]
\centering
\includegraphics[width=\columnwidth]{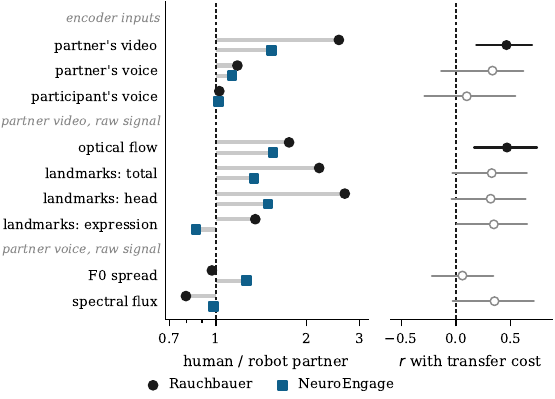}
\caption{HH–HR input dynamics and correlation with transfer cost. Left: human/robot temporal-variability ratios ($>1$: greater variation with human; no brain data). Right: per-participant correlations between Rauchbauer ($n=25$) HH–HR input gaps and HR-to-HH transfer cost, with $95\%$ bootstrap CIs (filled markers: uncorrected $p<.05$, CI excluding zero). NeuroEngage is omitted due to disjoint cohorts.%
}
\label{fig:inputs}
\end{figure}

Before model fitting, we compare input temporal variability as human-to-robot ratios (Figure~\ref{fig:inputs}, left). All partner-related encoder inputs vary less in the HR condition, while the unmanipulated participant voice stays near 1 in both corpora and serves as a negative control. Partner video shows the largest gap: $2.56\times$ in Rauchbauer vs $1.53\times$ in NeuroEngage.
Two encoder-independent raw-video measures confirm this pattern: dense optical flow (whole-frame motion: $1.75\times$ for HH in Rauchbauer, $1.54\times$ in NeuroEngage) and inter-ocular-normalized displacement of 478 MediaPipe face landmarks \cite{lugaresi2019mediapipe} ($2.20\times$ and $1.34\times$, respectively). Decomposing landmark motion into rigid head movement and non-rigid expression highlights the WoZ interface difference: Rauchbauer’s gap is driven by head movement ($2.67\times$ vs $1.35\times$ for expression), whereas NeuroEngage’s VR tracking narrows the head-movement gap to $1.49\times$ and closely matches human facial expression ($0.86\times$).

Partner voice shows a different pattern: its temporal variability stays near that of the HH condition in both corpora ($1.18\times$ in Rauchbauer and $1.13\times$ in NeuroEngage), even though leave-one-subject-out classification on raw acoustics or pitch alone perfectly separates HH from HR (AUC = 1.00 in both corpora, where 0.5 is chance; permutation $p=.0005$). Thus, partner voice differs between conditions, but without the large drop in dynamic variability observed for partner video.

Next, we test whether these input gaps covary with Rauchbauer’s HR-to-HH transfer cost (the drop from HH- to HR-trained encoders on held-out human runs; Figure~\ref{fig:inputs}, right, $n=25$). Transfer cost correlates most strongly with the partner-video gap ($r=+0.460$, $p=.021$), replicated by raw optical flow ($r=+0.465$), with weaker associations for partner voice ($r=+0.333$), transcript ($r=+0.120$), and own voice ($r=+0.098$). Because this link is correlational and does not survive Holm correction across the four channels ($p_{\mathrm{Holm}}=.082$), we treat it as suggestive rather than confirmatory; its replication with raw optical flow nevertheless shows it is not specific to the learned video representation.

\subsection{Visual Differences, Diffuse Transfer Costs}
\label{sec:anatomy}

\begin{figure*}[t]
\centering
\includegraphics[width=\textwidth]{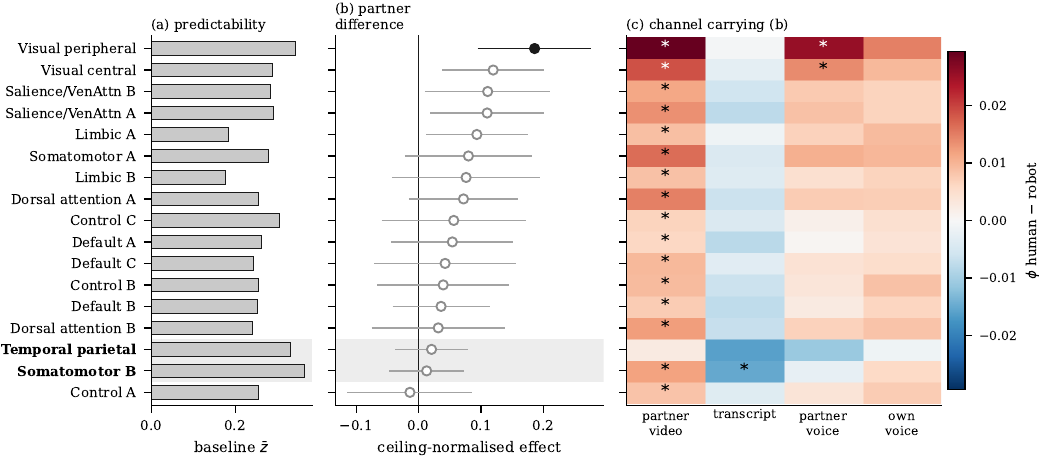}
\caption{Rauchbauer, held-out runs, $n=25$ paired, summarized over 17 Yeo functional networks and ordered by the condition effect. (a) Mean prediction accuracy of the pooled HH+HR encoder.
(b) HH--HR condition contrast with training fixed and test partner varied,
normalized by the mean accuracy in (a). Filled markers indicate $q<.05$
after Holm correction across the 17 networks using a two-sided sign-flip
permutation; whiskers show $\pm1.96$ SEM across participants. Shaded rows
mark the auditory and peri-sylvian networks discussed in the text.
(c) Shapley attribution of the condition contrast to the four input channels,
human minus robot; $*$ indicates $q<.05$ within a channel.}
\label{fig:anatomy}
\end{figure*}

We next ask which input channels drive HH–HR prediction differences and where these effects localize across the 17 functional networks \cite{yeo2011organization}. We compare two contrasts: fixing training and varying the test partner (\textit{condition difference}; normalized by baseline accuracy in Figure~\ref{fig:anatomy}), versus fixing the test partner and varying training (\textit{mistraining cost}).

\paragraph{The condition difference is focal and visual.}
Only the Visual peripheral network survives correction ($+18.6\%$, $q = .007$); Visual central is next but non-significant ($+12.0\%$, $q = .079$). By contrast, auditory/peri-sylvian networks, Temporal parietal ($+2.1\%$) and Somatomotor B ($+1.3\%$), rank near the bottom although their baselines are among the three highest ($\bar z = 0.332$ and $0.365$; Figure~\ref{fig:anatomy}a), whereas Visual peripheral, with a comparable baseline ($0.343$), ranks first. Thus, condition effects do not merely track baseline predictability, pointing to a predominantly visual rather than auditory HH–HR difference.

\paragraph{The cost of mistraining is not focal.}

Varying training on the same participants and runs reduces accuracy across all 17 networks ($d_z = +1.11$ to $+1.89$). Expressed per network as the matched model's advantage relative to the mismatched model's accuracy (on which scale the whole-brain HR-to-HH cost of Section~\ref{sec:transfer} is $+41.5\%$), the effect is led by Limbic B ($+75.5\%$), Limbic A ($+71.3\%$), Visual central ($+49.0\%$), and Default B ($+48.5\%$), with a max–min span of only $2.83\times$. Although magnitudes vary across networks ($\chi^2(16) = 60.6$, $p = 4 \times 10^{-7}$), the HR-to-HH deficit is whole-cortex rather than focal: all 17 networks show a significant effect. The reverse HH-to-HR cost affects only 5/17 networks (led by Control A at $+13.7\%$, Visual central at $+12.4\%$, and Temporal parietal at $+11.9\%$), consistent with the asymmetry of Section~\ref{sec:transfer}, and vanishes on input-driven accuracy (reversing in Limbic A/B and Default B, Section~\ref{sec:transfer}), so it cannot be attributed to conversational input.

\paragraph{Partner video carries the strongest condition difference.}
Shapley attribution across the four channels (Figure~\ref{fig:anatomy}c) shows the most consistent condition difference in the partner's video: its contribution is lower in HR in 16 of 17 networks ($q<.05$) with a drop in magnitude rather than spatial redistribution (mean $0.0280$ HH vs $0.0165$ HR; $0.0454$ vs $0.0160$ in Visual peripheral). The transcript, on the other hand, contributes more in HR in auditory/peri-sylvian and salience networks (significant in Somatomotor B, $q = .005$), consistent with the greater regularity of the scripted robot utterances.

Partner voice contributes similarly to auditory cortex across conditions (Somatomotor B: $0.0586$ human, $0.0611$ robot, $\Delta = -0.0024$, $q = 1.0$), with condition differences confined to the two visual networks, indicating no auditory reduction despite synthetic speech. Because the four channels are correlated streams, these attributions reflect relative rather than causal contributions.

On held-out Rauchbauer participants ($n=13$, five seeds), HR-to-HH cost is positive in all 17 networks and significant in six (led by visual, somatomotor, and salience; the limbic lead does not replicate). NeuroEngage shows no corrected network effects, though its disjoint cohorts limit power and should not be interpreted as evidence of absence.

\subsection{Cross-Corpus Transfer and Pooling}
\label{sec:pooling}

Here, every model is trained on pooled HH and HR conversations: one on Rauchbauer, one on NeuroEngage, and one on both corpora (Table~\ref{tab:pooling}). Across folds, held-out participants are excluded from all training groups so no tested participant contributes to the model predicting them.

\begin{table}[t!]
\centering
\small
\caption{Held-out-participant accuracy (mean $\tanh \hat z_s \pm$ SEM) by training corpus (rows) and test corpus/partner (columns). Within-column differences are paired; absolute accuracy is not comparable across columns.}
\label{tab:pooling}
\begin{tabular}{lcccc}
\toprule
 & \multicolumn{2}{c}{Rauchbauer} & \multicolumn{2}{c}{NeuroEngage} \\
\cmidrule(lr){2-3}\cmidrule(lr){4-5}
trained on & human & robot & human & robot \\
\midrule
Rauchbauer    & $.186{\pm}.014$ & $.161{\pm}.028$ & $.057{\pm}.013$ & $.081{\pm}.012$ \\
NeuroEngage  & $.110{\pm}.011$ & $.103{\pm}.021$ & $.082{\pm}.008$ & $.112{\pm}.012$ \\
both corpora & $.197{\pm}.015$ & $.173{\pm}.033$ & $.095{\pm}.011$ & $.112{\pm}.012$ \\
\midrule
participants & 13 & 12 & 26 & 19 \\
\bottomrule
\end{tabular}
\end{table}

Cross-corpus generalization is substantially worse than within-corpus: the matching single-corpus model strongly outperforms the mismatched one in every column by $+69.2\%$ ($p = .0002$) and $+56.8\%$ ($p = .020$) on Rauchbauer HH and HR, and $+44.3\%$ ($p = .019$) and $+37.2\%$ ($p = .0001$) on NeuroEngage. These losses exceed within-corpus partner-mismatch costs (Section~\ref{sec:transfer}), supporting H3: differences between corpora matter more for generalization than partner type within a corpus.

Joint training never reduces accuracy. On Rauchbauer, it yields non-significant gains over single-corpus training on HH ($+5.9\%$, Fisher-$z$ CI $[-.0001, +.0234]$) and HR ($+8.1\%$, $p = .24$). On NeuroEngage, it gains $+16.4\%$ on HH (17 of 26; bootstrap CI $[+.0004, +.0273]$ excludes zero, but the prespecified paired test is non-significant, $p = .064$), while HR is \emph{equivalence-established} ($+0.7\%$, $p = .88$). Decomposing the NeuroEngage HH gain shows that about $43\%$ is stimulus-independent (rising from $.0027$ to $.0086$), while the input-driven increase is small and non-significant ($+.0078$, $p = .37$), indicating no demonstrable gain in encoding the conversation itself.

\section{Discussion}
In this paper, we adapted a multimodal conversational fMRI encoding model to human--robot interaction and evaluated it across two datasets using the same robot platform but substantially different conversational tasks and WoZ interfaces. %

\subsection{Asymmetric HH--HR Transfer}
Answering RQ1, we find clear transfer asymmetry in Rauchbauer, consistent with our hypothesis. A model trained on HR conversation loses substantially more when predicting HH conversation than a model trained on HH conversation loses when predicting HR conversation. The asymmetry is clear within participants and persists once the stimulus-independent component of the shared task schedule is removed, so on input-driven accuracy, HR-trained models are worse on human conversation and no better on robot conversation. For unseen participants, both costs are present and point the same way, but their difference is not significant. In NeuroEngage, however, we detect no significant transfer cost in either direction, so the asymmetry should not be interpreted as a general property of HH and HR conversation.

One explanation consistent with the input analysis is that the Rauchbauer robot condition spans a narrower range of multimodal dynamics than its human condition, particularly in the partner video. Larger video gaps also tend to predict larger HR-to-HH transfer costs, although this correlational association does not survive correction across channels. Nevertheless, together with the smaller visual gap and absence of significant transfer asymmetry in NeuroEngage, it suggests that transfer may depend on how well the HR condition preserves the multimodal dynamics present in HH conversation, rather than on partner category alone.

These results also qualify the use of HH data for HR modeling. In Rauchbauer, HH-trained models transfer to HR more readily than HR-trained models transfer to HH, suggesting that conversational data containing a broader range of human-like dynamics can provide a useful starting point for HR encoding. However, the poor cross-corpus transfer observed in RQ3 shows that this advantage should not be interpreted as universal pre-training across tasks, languages, or interaction settings.

\subsection{Transfer Effect Localization in the Brain}
The following network-level findings answering RQ2 focus on the Rauchbauer dataset, as its within-subject design allows for direct, paired comparisons between HH and HR conditions. Overall, when the model is trained jointly on both conditions, predictability is particularly high in temporal and peri-sylvian cortices (Temporal Parietal and Somatomotor B), reflecting core language production and comprehension areas. However, the condition difference between human and robot partners for this joint model is highest in visual networks and close to zero in language regions. This aligns with \citet{torubarova2023investigating}, who found increased visual activation during turn initiation in the HH condition, matching the higher visual input variability of our human partner. Conversely, while some group-average studies report increased auditory activation when listening to the robot in Rauchbauer \cite{hogenhuis2022domain,torubarova2023investigating}, our results provide a complementary perspective: temporal variance of voice embeddings was similar across partners, and we detected no difference in the partner's voice contribution (Figure~\ref{fig:anatomy}c). Notably, while self-supervised models have previously been used for natural speech brain encoding \cite{vaidya2022self}, they have not been tested on TTS audio. Our results suggest that these models can also encode synthetic speech: we detect no reduction in the partner-voice contribution in the auditory cortex.

Some previous studies report social cognition areas modulated by partner identity \cite{rauchbauer2019brain,spatola2022precuneus}. While we found no significant condition difference in the corresponding networks for the jointly trained model, the mistraining cost revealed an additional effect. Applying a robot-trained model to human data reduces prediction in every network, with the largest relative effects in Limbic A/B, suggesting the robot-specific mapping lacks the sociocognitive and affective representations required to encode the socioaffective complexities of HH conversation. The converse cost, a human-trained model applied to robot data, is weaker and rests on the stimulus-independent component: on input-driven accuracy the human-trained model is numerically ahead on robot conversation, significantly so only in Limbic A/B and Default B. We therefore do not interpret its network pattern as evidence that HRI recruits distinct mechanisms.

\subsection{Generalization and Joint Training}
Answering RQ3, cross-corpus generalization is substantially worse than within-corpus generalization and than HH--HR mismatch within a corpus. The two datasets differ simultaneously in language, task, temporal structure, participant design, and WoZ interface, so the present study cannot attribute this corpus effect to any single factor. The result nevertheless shows that partner identity is only one source of distribution shift for conversational brain encoding models.
Joint training produces no observed decrease in any of the four test conditions. On Rauchbauer, the joint model is numerically but not significantly ahead of Rauchbauer-only training. On NeuroEngage, it shows a numerical gain for HH conversation and is equivalent for HR conversation, and much of that gain is stimulus-independent rather than an improved encoding of the conversational input itself. Pooling therefore appears promising, raising the possibility that larger and more diverse training datasets could further improve stimulus-driven neural encoding.

\subsection{Implications for HRI}
In short, a shared model can predict brain responses to HH and HR conversation; partner differences lie mainly in visual processing; and how human-like the robot's behavior is relates to how well neural models transfer. This suggests three uses. (i) \emph{Affective computing:} a trained model predicts brain responses from video, audio and text alone, so it can be applied to existing HRI recordings, giving a brain-informed representation to use alongside behavioral features, e.g.\ for engagement; whether it adds to behavioral features is an open question. (ii) \emph{Data-efficient HRI neuroscience:} HR fMRI data are scarce, and in Rauchbauer, once the stimulus-independent component is removed, HH-trained models encode robot conversation at least as well as HR-trained ones, which motivates HH pre-training with HR fine-tuning within a task setting, given the poor cross-corpus transfer. (iii) \emph{In-silico hypotheses:} candidate robot behaviors, such as natural versus scripted head motion, can be compared on predicted responses before targeted fMRI studies; our visual-versus-auditory result illustrates such a hypothesis.

\section*{Conclusion}
This work extends predictive neuroscience to naturalistic HRI by adapting a multimodal brain encoding model to HH and HR conversations. Across two corpora, our results suggest that transfer depends not only on whether the partner is human or robotic, but also on how similar the multimodal dynamics of the interaction are: Rauchbauer shows asymmetric transfer alongside a large reduction in partner-video dynamics, whereas NeuroEngage shows no significant transfer cost in either direction. Partner differences are expressed most clearly in visual dynamics reflected in the visual cortex, while training on a mismatched partner produces a broader reduction in prediction across the cortex. At the same time, cross-corpus differences in task, language, and interaction design remain a larger obstacle to generalization than partner mismatch within a corpus. Together, these findings support the use of brain encoding models as a complementary tool for studying continuous HRI and suggest that preserving human-like multimodal dynamics may improve the transferability of neural models between HHI and HRI.

\section*{Code Availability}
Analysis code, configuration files, and the scripts for tables and figures are available at \url{https://github.com/ricardocsantana/TribeHRI}.

\begin{acks}
This work was partially supported by the Wallenberg AI, Autonomous Systems and Software Program (WASP) funded by the Knut and Alice Wallenberg Foundation, and by Digital Futures.
The computations and data handling were enabled by resources provided by the National Academic
Infrastructure for Supercomputing in Sweden (NAISS) on Arrhenius (project NAISS 2026/4-1188), partially funded by the Swedish Research Council through grant agreement no.\ 2022-06725.
Computational resources were also provided on the Berzelius system funded by the Knut and Alice Wallenberg Foundation and operated by NAISS at the National Supercomputer Centre (project Berzelius 2026-153).
\end{acks}

\bibliographystyle{ACM-Reference-Format}
\bibliography{refs}

\end{document}